\documentclass[conference]{IEEEtran}
\usepackage{times}
\usepackage[numbers,sort&compress]{natbib}

\usepackage{xcolor}
\usepackage{multicol}
\usepackage{graphicx}
\usepackage[utf8]{inputenc}
\usepackage[T1]{fontenc}
\usepackage[english]{babel}
\usepackage{microtype}
\usepackage{mathtools}
\usepackage{amsfonts, amsthm, amssymb}
\usepackage{csquotes}
\usepackage[bookmarks=true]{hyperref}
\usepackage[capitalise]{cleveref}
\usepackage{algorithm}
\usepackage{algpseudocodex}
\usepackage{siunitx}
\usepackage{booktabs}
\usepackage{array}
\usepackage{adjustbox}

\usepackage{etoolbox}
\newcounter{mybibcount}
\pretocmd{\bibitem}{%
  \stepcounter{mybibcount}%
  \ifnum\value{mybibcount}=7\relax 
    \newpage
  \fi
}{}{}

\theoremstyle{remark}

\newtheorem{definition}{Definition}
\newtheorem{lemma}{Lemma}
\newtheorem{theorem}{Theorem}

\crefname{paragraph}{Sec.}{Secs.}
\crefname{section}{Sec.}{Secs.}
\crefname{equation}{Eq.}{Eqs.}
\crefname{remark}{Rem.}{Rems.}

\begin{document}
\title{Multi-Robot Pushing with Differential Drive Dynamics in Cluttered Scenes}

\author{\IEEEauthorblockN{Tilman Burghoff,
Christoph Scherer, Marc Toussaint and
Wolfgang Hönig}
\IEEEauthorblockA{Technische Universität Berlin\\
\{t.burghoff,c.scherer,toussaint,hoenig\}@tu-berlin.de}}

\maketitle

\begin{abstract}
Non-prehensile mobile manipulation is challenging, especially with non-holonomic robots.
We plan motions for a team of differential drive robots to push an object in environments cluttered with obstacles.
A central insight is that for fixed robot positions, the  system kinematically behaves like a swerve-steering car, where each robot acts as a wheel and the robots' headings determine the center of rotation.
Unlike a car, however, the robots can reposition themselves around the object. While this costs time, it enables sharper turns.
A planner therefore has to decide when to push using an existing configuration and when to reconfigure.
We propose an optimization-based planner that plans a sequence of arcs and reconfigurations.
We propose constraints that avoid fixed time discretization and use a closed-form collision formulation, which enables long-horizon planning and pushing through narrow gaps.
We show probabilistic completeness and that,
empirically, our planner significantly outperforms the current state-of-the-art for holonomic robots and can compute effective solutions efficiently for the non-holonomic case. Additionally, we demonstrate that our model assumptions transfer successfully to the real world.
\end{abstract}

\section{Introduction}
\label{sec:intro}

Mobile robots are commonly restricted in their interaction with the environment; the main manipulation strategy available to them is pushing.
Especially in cluttered scenes, pushing with a team of robots requires long-horizon plans, as the poses of the robots determine which pushes can be executed.
While pushing with mobile robots has been a longstanding research topic~\cite{stueber2020lets}, 
to the best of our knowledge no long-horizon planner for non-holonomic robots collaboratively pushing an object in cluttered scenes has been developed. Controller-based solutions have been developed for non-holonomic pushing, but either do not consider obstacles and/or object-ground friction~\cite{bertoncelli2022contact,fukao2025swarm,ebel2024cooperative}, or only consider a single pusher~\cite{tang2023unwieldy}. 

In the holonomic case, the closest related work is by \citet{tang2024collaborative}. The authors use a discrete planner computing a path for the object, with obstacles inflated to ensure the robots can attach anywhere on the object's border, followed by a hybrid search that splits it into constant-twist arcs  defined by the positions the robots push from.
In comparison, we consider non-holonomic robots and develop a planner that jointly reasons about box motions and robot assignment.
In our results, we show that we have a significantly higher success rate in cluttered scenes.

Unlike prior NLP formulations using arcs (e.g.~\cite{rosmann2017kinodynamic,zhou2020pushing}), we contribute novel efficient collision constraints and an optimization-based formulation that directly allows the optimizer to reason over robot reconfigurations for multiple robots.
\section{Problem Statement}
\label{sec:setting}

We control $N$ robots that are tasked with pushing a box in a 2D workspace cluttered with obstacles.
We aim to find plans for pushing the box to its goal using a centralized, offline planner with full state information.
The robots are differential drive disk robots of radius $r$ with wheel track width $w_r$. We assume first order differential drive dynamics, where the state is a pose in $\mathrm{SE}(2)$ and actions are wheel speeds $(u_{l}, u_{r})$ bounded by $u_\mathrm{max}$.
The box is rectangular and of size $2a\times2b$ with mass $m_b$ and uniform friction with the ground with friction coefficient $\mu_b>0$.
We want to push this box quasi-statically from its start pose $q_s=(x_s,y_s,\varphi_s)\in\mathrm{SE}(2)$ to its goal pose $q_g\in\mathrm{SE}(2)$.
Obstacles are disk-shaped and given by their centers $o_m\in\mathbb{R}^2$ and radii $r_{o,m}$ for $m=1,\dots,M$.
We assume that the robots start in contact with the box with freely chosen positions. Additionally, the forces along its heading and lateral direction a robot can compensate are bounded by $F_h$ and $F_l$ respectively.

\begin{figure}
    \centering
    \includegraphics[width=0.8\linewidth]{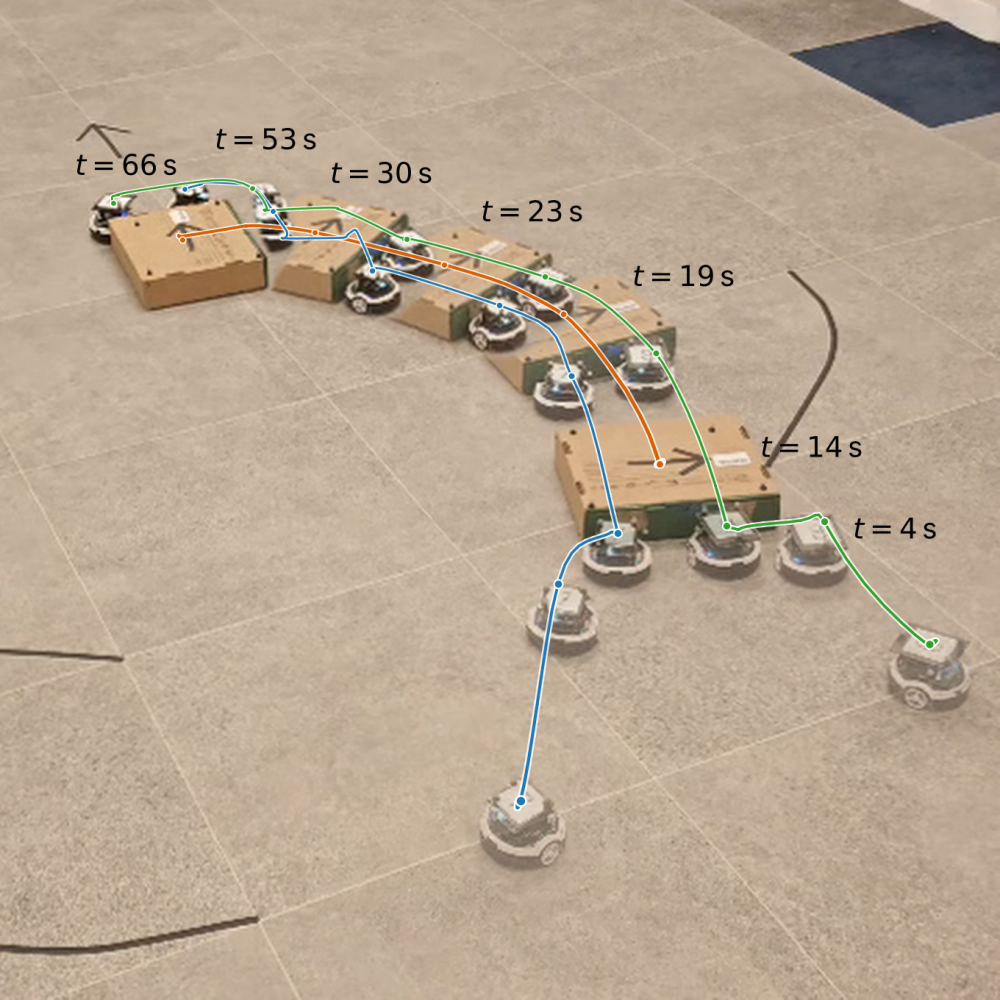}
    \caption{Real-world experiment of two Pololu 3pi+ robots (blue, green) pushing the box (orange) to the goal.}
    \label{fig:physical-robots}
\end{figure}

\section{Method}
\label{sec:method}
Consider a box with differential drive robots in contact at fixed positions and able to turn in place. Turning the robots such that all their axles intersect in a common point leads to the system turning around that point. In particular, for any box twist $\xi=(v_1,v_2,\omega)\in\mathbb{R}^3$, we can turn the robots so that the system can drive that twist~\cite{fukao2025swarm}. However, in our setting the robots are only attached by stiction, which constrains the twists the system is able to execute; each robot acts as an independent wheel, with the steering radius determined by the friction cone. 
However, we could drive the robots to new positions, which takes longer than just changing their heading, but allows us to drive a different set of twists.
In essence, the system behaves like a reconfigurable swerve-steering robot, where we need to decide for each arc whether to keep the current configuration or reconfigure. 
We leverage this insight to create a non-linear program.

\subsection{The Optimization Problem}\label{sec:nlp}
Since the system follows an arc for fixed robot poses, we write our optimization problem as a series of arcs, with potential reconfigurations of robots in between. 
We optimize the time it takes to drive a sequence of $k$ arcs. To that end, we parametrize each arc $i\in\{1,\dots,k\}$ with the decision variables $\xi_i=(v_i,\omega_i)$ as the twist of the box, $t_i\ge0$ as the duration it is driven, and the robot positions $\sigma_{i,j}\in \mathbb{R}$, given as the arc-length the robot center traces when moving around the box, 
the robot heading angles $\theta_{i,j}\in \mathbb{R}$
and the forces $f_{i,j}\in\mathbb{R}^2$ the robots apply on the box for $j=1,\dots,N$.
This mirrors the classic time-elastic band (TEB) planning methods~\cite{roesmann2012trajectory}, as we can equivalently express the problem as a series of box poses $q_i=(x_i,y_i,\varphi_i)$ with timing delta $t_i$ between them. We have the following optimization problem.
\begin{subequations}\label{eq:nlp}
\begin{align}
    \min_{v,\omega,t,\sigma,f}&\sum_{i=1}^{k}t_i+\sum_{i=1}^{k-1}\hat t_i +\varepsilon_\mathrm{reg}f_\mathrm{reg}\label{eq:makespan}\\
    \text{subject to} \notag\\
    q_{i} &= \Gamma(q_{i-1}, v_i,\omega_i,t_i)\label{eq:dynamics}\\
    q_0&=q_s\notag\\
    q_k&=q_g\notag\\
    \hat t_i &\ge t_\mathrm{re}\bigl((\sigma_{i,j},\theta_{i,j}),(\sigma_{i+1,j},\theta_{i+1,j})\bigr)\label{eq:reconfig}\\
    t&\ge0\notag\\
    \text{Robot\,}&\text{\,Constraints}\label{eq:rob-constr}\\
    \text{Force\,}&\text{\,Constraints}\label{eq:force-constr}\\
    \text{Collision\,}&\text{\,Constraints}\label{eq:coll-constr}
\end{align}
\end{subequations}

\subsubsection{Objective \eqref{eq:makespan}}
We minimize the makespan given by the arc times $t$ and the reconfiguration times $\hat t_i$. We introduce a regularization term on the robot forces \begin{equation}\label{eq:force-reg}
    f_\mathrm{reg}=\sum_i\sum_j\lVert f_{i,j}\rVert^2\,, 
\end{equation}
for some small $\varepsilon_\mathrm{reg}>0$, as otherwise the forces have $2N-3$ degrees of freedom. 

 \subsubsection{Dynamics \eqref{eq:dynamics}}\label{par:dyn} When driving a fixed body twist $(v,\omega)$ for a time $t$, the dynamics are given as \[
\Gamma(q,v,\omega,t)  =\begin{bmatrix}
(x,y)^T +  t\Phi(t\omega)\tilde v\\
\varphi + t\omega
\end{bmatrix}\,,
\]
where $\tilde v$ is the velocity $v$ expressed in the world frame and the arc map $\Phi(t\omega)$ integrates the twist along the circular arc.

\subsubsection{Reconfiguration Bound \eqref{eq:reconfig}}\label{par:reconfiguration} For differential drive robots, there are two types of reconfigurations: robots could turn in place, or they could move to a new position, and both incur different costs. Consider a robot moving from the pose $(\sigma_1,\theta_1)$ to $(\sigma_2,\theta_2)$ (with potentially $\sigma_1=\sigma_2)$. Turning in place between heading angles $\theta_1$ and $\theta_2$ only requires $t_\mathrm{turn}(\theta_1,\theta_2) = d_\theta(\theta_1,\theta_2)/\hat\omega$, where $d_\theta$ is the angular distance and $\hat\omega$ the angular reconfiguration speed. Changing places on the other hand requires the robot to turn, drive and turn again. Let $\psi_1,\psi_2$ denote the heading angles at the start and goal position of the reconfiguration (depending on the tangent angle of the box face, and the direction of travel around the object). 
Repositioning then takes $t_\mathrm{drive}=t_\mathrm{turn}(\theta_1,\psi_1) + (\lvert \sigma_1-\sigma_2\rvert)/\hat v + t_\mathrm{turn}(\psi_2,\theta_2)$
for the straight-line reconfiguration speed $\hat v$. 

Deciding whether to turn in place or move would introduce either a binary variable or lead to a discontinuity in the reconfiguration costs. We therefore introduce a minimum drive distance $\sigma_\mathrm{min}$ and penalize driving in the turn-in-place costs with the linear slope $
K = \pi/(\tilde\omega\sigma_\mathrm{min})$.
Using a soft minimum, we then switch to the drive costs for distances greater than $\sigma_\mathrm{min}$ by
\begin{equation}\label{eq:reconf-costs}
t_\mathrm{re} = 
  \min(t_\mathrm{turn} + K\lvert \sigma_2-\sigma_1\rvert,\ 
  t_\mathrm{drive}).
\end{equation}

\subsubsection{Robot Constraints \eqref{eq:rob-constr}}\label{par:rob-constr} As these constraints hold per arc, we assume a fixed arc and drop the index.
Since we consider homogeneous robots, 
there always exists a reconfiguration that keeps the cyclic order of the robots. Since such a reconfiguration is drivable without overtaking, we constrain the robots to keep their cyclic order.
In addition, we constrain the robots to keep a minimum distance from the corners, as robots close to the corner are prone to slipping off the box.

During an arc with twist $(v,\omega)$, all axles have to intersect in the center of rotation, or, equivalently, the heading has to be tangential to the arc. Given a target twist and a robot with its axle center at $z$ and heading $h$, all expressed in box frame, we get
\begin{equation}\label{eq:heading-constr}
\omega(c-z)\cdot h=(v^\perp - \omega z)\cdot h=0\,,
\end{equation}
where $(x,y)^\perp=(-y,x)$ is a rotation $90^\circ$ counterclockwise and $c=v^\perp/\omega$ is the center of rotation. We multiply by $\omega$ to avoid the singularity for straight lines.

Furthermore, as the wheels of all attached robots have to drive  with the velocity $v+\omega z_j^\perp$ and the same angular velocity as the box, the necessary wheel speeds are given as \[
\left(v+\omega z_j^\perp\right)\cdot h_j\pm\frac{w_r}{2}\omega\,.\]
We constrain them by the robot's maximum wheel speeds $u_\mathrm{max}$, which implicitly constrains the maximum magnitude of the box twist.

\subsubsection{Force Constraints \eqref{eq:force-constr}}\label{par:forces} We follow \citet{tang2024collaborative} for the force constraint formulation. In particular,  we assume quasi-static pushing (i.e.~no acceleration) and use an ellipsoidal approximation of the limit surface~\cite{lynch1992manipulation}. We constrain the force that each robot transmits to lie within a friction cone and point into the object, to ensure every robot pushes the object without sliding. The total wrench the robots apply must balance the friction wrench of the object computed via the limit surface. As this only constrains $3$ degrees of freedom of the robot-object forces $f_{i,\cdot}\in\mathbb{R}^{2N}$ for each arc $i$, we add the regularization term \eqref{eq:force-reg} to the cost function. Lastly, we bound the forces each robot experiences along its heading and laterally by $F_h$ and $F_l$ respectively.

\subsubsection{Collision Constraints \eqref{eq:coll-constr}}\label{par:collision} As these constraints hold per arc, we assume a fixed arc and drop the index. We derive a closed form solution for the minimum distance between an arc and a point. This allows us to define $d(\xi,p,o)$, where $\xi=(v,\omega)$ is a body-twist, $p$ a point moving along the arc in body frame (e.g.~the center of a robot pushing the box), and $o$ a stationary point (i.e.~the center of an obstacle), expressed in the body frame at the start of the arc. 
Without loss of generality, assume that $p=(0,0)$, because otherwise we could consider the twist $(v+\omega p^\perp,\omega)$ and $\bar o= o-p$.
Our formulation mirrors that of concurrent work by~\citet{rizvi2026interceptor}, who compute the distance between an obstacle and a circular arc of fixed turning radius and treat straight segments as a separate case. In contrast, our formulation is a single expression in the twist $(v,\omega)$ that smoothly interpolates between curved and straight arcs, which enables us to use it within the optimization problem.

For a given twist,
we can compute the signed distance to the circle as \[
\bar d=\frac{\lVert \omega o-v^\perp\rVert - \lVert v\rVert}{\lvert \omega\rvert}\,,\]
which is singular for $\omega=0$.
We multiply numerator and denominator by $\lVert\omega o - v^\perp\rVert + \lVert v\rVert$ 
and remove $\omega/\lvert \omega\rvert$ which leads to \[
\tilde d= \left\lvert\frac{\omega\lVert o\rVert^2 - 2\,o\cdot v^\perp}{\lVert\omega o - v^\perp\rVert + \lVert v\rVert}\right\rvert\,,\]
which is non-singular for any $\xi\neq0$, and converges for $v=0$, $o\to0$ to $0$.
Additionally, as we drive a twist only for a time $t$, we compute the time of the closest approach.
This happens at the angle
\[
\alpha^*=\operatorname{atan2}(\omega o\cdot v, \lVert v\rVert^2 - \omega o\cdot v^\perp)\]
and therefore $t^*=\alpha^*/\omega\operatorname{mod}2\pi/\lvert\omega\rvert$. Note that for $\omega\to0$, we get $t^*\to o\cdot v/ \lVert v\rVert^2$ for $o\cdot v\ge 0$ (otherwise, the shortest distance is given by the start pose). 
Now, if $0\le t^*\le t$, we can take the distance $\tilde d$, and otherwise the minimum of the distance to $o$ at the start and end pose of the arc.
To compute the object-obstacle distance, we cover the object in disks and use the distance of their centers to the obstacles to constrain the object to be collision free along the arc. We treat the robots the same.

\subsubsection{Holonomic Robots}\label{sec:holo-constr} When instead evaluating holonomic robots, we can simplify some constraints. Namely, we change the reconfiguration cost \eqref{eq:reconf-costs} to only consider the outline distance, the force and wheel speed limits on the robots to a force magnitude and velocity magnitude limit and remove the heading constraint \eqref{eq:heading-constr} and the heading angle from the optimization problem.

\subsection{The Planner}\label{sec:planner}

\Cref{alg:planner} describes the planning algorithm as pseudo-code that takes as input the world $\mathcal W$, an initial guess for the number of arcs $k$, and compute budget $B$.
We begin by adjusting the number of arcs $k$, potentially depending on previous iterations or the remaining budget. We provide an initial guess to the optimizer, for example, by finding a box path via RRT and fitting it using $k$ arcs, which we disturb by a small amount $\varepsilon_\mathrm{noise}$ of Gaussian noise.
After obtaining a solution, we post-process it to remove some planning artifacts.

\begin{algorithm}
\caption{The planner}
\label{alg:planner}
    \begin{algorithmic}[1]
\Function{Planner}{$\mathcal{W}, B, k$} 
\State $\mathrm{solved}\gets\mathrm{false}$
\While{within budget $B$ and not $\mathrm{solved}$}
    \State $k\gets\mathtt{schedule\_k}(k,B)$
    \State $x\gets\mathtt{propose\_warmstart}(\mathcal{W}, k)$
    \State $x\gets x+\varepsilon_\mathrm{noise}\eta,\quad \eta\sim \mathcal{N}(0,1)$
    \State $x\gets \mathtt{optimize}(x, \mathcal{W}, k)$
    \State $\mathrm{solved}\gets\mathtt{feasible}(x,\mathcal{W})$
\EndWhile
\If{not $\mathrm{solved}$}
    \State \Return \enquote{No solution found}
\EndIf
\State $x\gets\mathtt{merge}(x)$ 
\State $x\gets\mathtt{plan\_reconf}(x)$
\State $x\gets\mathtt{snap}(x)$
\State \Return $x$
\EndFunction
\end{algorithmic}
\end{algorithm}

\subsubsection{Post-Processing}\label{sec:post-process}
The solution might contain very small arcs with $t\approx0$, which still require reconfiguration. We therefore remove all arcs with $t<0.01$ and repair the resulting gaps by modifying the goal of the previous arc  by changing the robot headings. 
Since this might change the reconfiguration costs, we recompute the reconfigurations by trying the $N$ order-preserving robot-goal assignments and taking the fastest one. Lastly, as a robot might move a very small distance, we snap robots that move less than $\sigma_\mathrm{min}$ (cf. \Cref{par:reconfiguration}) to the initial position of their reconfiguration, and only change the heading according to the new arc. We revert a post-processing step if the resulting plan fails the validation (e.g. collisions or no feasible force assignment) or has a higher makespan.

\begin{figure*}
    \centering
    \includegraphics[width=0.9\linewidth]{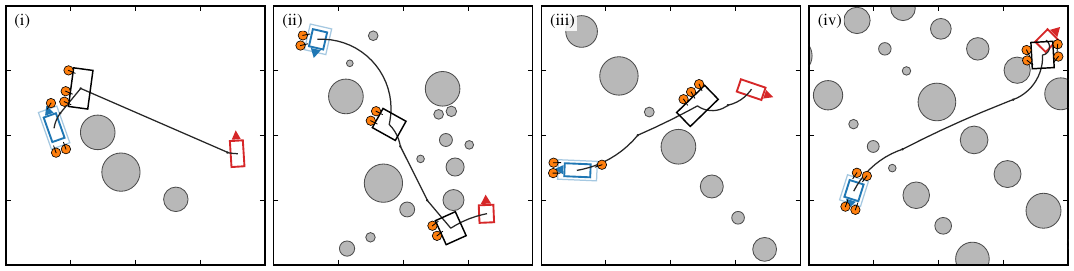}
    \caption{The four settings we consider, with example scenes and plans: i) Sparse Clutter, ii) Dense Clutter, iii) Small Gaps, iv) Multi-Gap.
    Orange circles are robots, blue is the start pose of the box, red its goal pose, and gray circles show obstacles. Reconfiguration box poses are shown inflated for visibility.
    }
    \label{fig:exps}
\end{figure*}

\subsubsection{Properties of the Planner}
We show that the planner is probabilistically complete if a plan $x^*$ with certain properties exists, which we call a robustly feasible plan.
\begin{definition}[Robustly Feasible Plans]
    We call a plan $x^*$ parametrized by the NLP formulation \emph{robustly feasible} if all inequality constraints hold strictly (e.g.~it admits some minimal clearance around obstacles and each arc has duration $t>0$), every reconfiguration can be executed with positive clearance without changing the cyclic order of the robots, and no robot is located at the center of rotation of an arc (i.e.~has a non-zero velocity in world frame).
\end{definition}
Note that this mirrors the notion of robustly feasible problems for sampling-based planners~\cite{karaman2011sampling}: as each arc-obstacle distance is strictly greater zero and there are a finite number of these distances, there exists a $\delta>0$ bounding all robot and box to obstacle distances from below, i.e. we obtain strong $\delta$-clearance.
\begin{lemma}
    A robustly feasible plan satisfies LICQ, i.e.~the gradients of active constraints in \Cref{eq:nlp} are linearly independent.
\end{lemma}
\begin{proof}[Proof sketch]
At a robustly feasible plan, only the equality constraints are active. The dynamics, wrench balance, twist, and heading constraints each determine one block of variables, namely the poses, wrench, twist, and headings, where the derivatives of the heading constraints are the non-zero robot velocities. Scaling the forces of an arc moves its limit surface constraint, while moving $w$ along the limit surface and changing $s$ of an arc with $0<\lvert\omega_it_i\rvert<2\pi$ moves its end pose, and thus the goal constraint, in three directions. The Jacobian is therefore block triangular with full rank blocks on its diagonal.
\end{proof}

\begin{theorem}[Probabilistic Completeness]\label{rem:completeness}
    If a robustly feasible plan $x^*$ exists, the planner finds a feasible plan with probability one given infinite budget.
\end{theorem}
\begin{proof}[proof sketch]
Run \Cref{alg:planner} with $B=\infty$.
We choose $k$ in each iteration by sampling from a geometric distribution.
Since the plan $x^*$ satisfies LICQ, there exists an open neighborhood $U$ such that the optimizer converges. Now, each round samples $k^*$ and an initialization in $U$ with positive probability. Since the rounds are independent, the planner terminates with probability one. As post-processing does not invalidate a valid plan, we obtain probabilistic completeness. 
\end{proof}

\section{Experiments}
\label{sec:experiments}

\subsection{Setup}\label{sec:setup}
We implement the planner in Python and use CasADi with IPOPT as the solver for the planner's NLP.
All experiments are running on a machine with a Threadripper 7975WX CPU and 128 GB RAM. We constrain the planner to run on a single core. 
We evaluate our planner in the scenes we describe in \Cref{sec:scenes}. We warm-start the solver by computing a geometric box-path using RRT with random shortcutting and subsampling it at fixed intervals to get $k-1$ poses, which we connect with arcs. We start with $k=5$ arcs and grow $k$ by $2$ on each failed attempt. However, in our experiments, $96.5$\% of solved scenes were solved in the first attempt. To ensure reconfigurations are feasible (i.e.~that the robots can drive around the box), we grow the box by $2r+\varepsilon_\mathrm{rec}$ for collision checks during reconfigurations.
We validate the results first using a kinematic rollout of the plan, checking that the arcs and reconfigurations are collision free, as well as checking that the plan respects the wheel speed limits and force constraints. 
In addition, we validate a plan using a Mujoco simulation with $N$ Pololu 3pi+ 2040 robots with a custom controller we describe in \Cref{sec:controller}. A rollout counts as successful in simulation if the box lands within $2$\,cm and $5^\circ$ of the goal pose.

\subsubsection{Scenes}\label{sec:scenes}
We consider two box shapes, using a box spanning $27\times22.5$\,cm and a long box of size $40\times20$\,cm. All scenes are in a $4\,\mathrm{m}\times 4\,\mathrm{m}$ arena. We consider $N\in\{2,3,4\}$ differential-drive robots, modeled after the Pololu 3pi+. We sample a start pose $q_s$ uniformly in $[0.3,0.8]\times[0.5,3.5]\times[0,2\pi)$ and a goal pose $q_g$ uniformly in $[3.2,3.7]\times[0.5,3.5]\times[0,2\pi)$. For all scenes, we sample disk obstacles with radii uniform in $[0.05,0.3]$\,m.
We consider the following settings:
\begin{enumerate}
    \item \textbf{Sparse Clutter} $M=3$ Obstacles, with centers sampled uniformly in $[0.9,3.1]\times[0.2,3.8]$\,m. Obstacles that overlap get redrawn.
    \item \textbf{Dense Clutter} $M=15$ Obstacles, drawn the same as sparse clutter.
    \item \textbf{Small Gaps} A row of obstacles, placed on a line separating start and goal. 
    Obstacles are placed such that the gap between neighboring obstacles is $\delta$, with $\delta\sim U([2\min(a,b)+\varepsilon_\mathrm{gap}, 2\max(a,b)+\varepsilon_\mathrm{gap}])$.
    \item \textbf{Multi-Gap} Three lines are drawn as in the Small Gap scene, each with its own $\delta$.
\end{enumerate}
See \Cref{fig:exps} for an example of each setting. Overall, this results in $2\cdot3\cdot4=24$ scene variations.

\subsubsection{Control Strategy}\label{sec:controller}
External disturbances and model mismatch require closed-loop tracking of the planner's solutions. 
For this, we introduce a centralized nominal controller that calculates the required twist to reach the end pose of the current arc and adjusts the headings of the robots using \Cref{eq:heading-constr}.
However, this approach is limited to correcting small disturbances and fails if the box drifts too far off the nominal path or robots lose contact. 

We therefore introduce an additional \emph{recovery} controller running on top of the nominal controller.  The recovery gets triggered if the box moves off the nominal path. The recovery controller replans with increasing scope: first, it tries to reach the end pose of the current arc by fitting a single arc, then by using two arcs. If both attempts fail, it replans the whole trajectory.

\subsection{Results}

\begin{table}[t]
\centering
\caption{\small Results of the planner, averaged over the two box shapes, $N\in\{2,3,4\}$ robots and $100$ samples per scene, with $95$\% CI. we report the planning time for successes, the planning success, the number of reconfigurations, the success in simulation, the makespan ratio between simulation and the kinematic rollout, and the number of times the recovery controller was triggered.}
\label{tab:results}
\setlength{\tabcolsep}{3pt}
\begin{adjustbox}{max width=\columnwidth}
\begin{tabular}{@{}l
  S[table-format=1.1] @{\,} >{\tiny$\pm$\,}l
  S[table-format=3.1] @{\,} >{\tiny$\pm$\,}l
  S[table-format=1.1] @{\,} >{\tiny$\pm$\,}l
  S[table-format=3.1] @{\,} >{\tiny$\pm$\,}l
  S[table-format=1.1] @{\,} >{\tiny$\pm$\,}l
  S[table-format=1.1] @{\,} >{\tiny$\pm$\,}l
@{}}
\toprule
Scene & \multicolumn{2}{c}{$t_\mathrm{pl}$ [s]} & \multicolumn{2}{c}{Plan [\%]} & \multicolumn{2}{c}{$n_\mathrm{reconf}$} & \multicolumn{2}{c}{Sim [\%]} & \multicolumn{2}{c}{$T_\mathrm{sim}/T_\mathrm{plan}$} & \multicolumn{2}{c}{$n_\mathrm{recov}$} \\
\midrule
Sparse & 1.4 & 0.1 & 100.0 & 0.0 & 0.9 & 0.1 & 87.2 & 2.7 & 2.7 & 0.1 & 2.8 & 0.2 \\
Dense & 3.1 & 0.2 & 98.7 & 0.9 & 1.4 & 0.1 & 73.1 & 3.5 & 2.8 & 0.1 & 3.1 & 0.2 \\
Gap & 4.4 & 0.4 & 99.0 & 0.8 & 1.1 & 0.1 & 79.0 & 3.3 & 2.5 & 0.1 & 2.6 & 0.2 \\
Multi-Gap & 8.4 & 0.5 & 70.5 & 3.6 & 1.5 & 0.1 & 59.8 & 4.6 & 2.9 & 0.1 & 2.6 & 0.2 \\
\midrule
All & 4.0 & 0.2 & 92.0 & 1.1 & 1.2 & 0.0 & 76.0 & 1.8 & 2.7 & 0.1 & 2.8 & 0.1 \\
\bottomrule
\end{tabular}
\end{adjustbox}
\end{table}

\subsubsection{Evaluation in Simulation}
With the setup as described in \Cref{sec:setup}, we get $92$\% success for the planner, which takes on average $4$ seconds to find a feasible solution. The longer planning time in the gap scenes is due to the warm-start, as the RRT takes on average $2.9$ and $5.2$ seconds in Gap and Multi-Gap scenes, respectively, compared to $<0.5$ in the other scenes. For successful plans, $76$\% succeed in simulation. This is mostly due to scenes with $N=2$ robots only succeeding in $57.9$\% of cases, in particular in the Multi-Gap scene with a success rate of only $23$\%. 
Makespan in simulation is on average $2.8$ times as long, due to three factors: A slower tracking of the arcs, longer repositioning times, and recoveries. All results can be found in \Cref{tab:results}.

\subsubsection{Comparison to KG-HS}
We compare our planner against the KG-HS planner introduced by~\citet{tang2024collaborative}.\footnote{Implementation provided in personal communication with the authors.}
Since their planner only considers holonomic robots, we adapt our constraints as described in \Cref{sec:holo-constr}. We scale our scenes to match the sizes their planner is tuned for. We evaluate our planner with a planning budget of $20$\,s and KG-HS with a budget of $100$\,s which is well beyond the planning times reported by the authors and should account for the scenes and single core restriction. As \citet{tang2024collaborative} consider wrench balance as a penalty term rather than exact constraints, we only measure the geometric feasibility of their plans.\footnote{Of their geometrically feasible plans, $70$\% have feasible forces wrt.~our strict constraints.} \Cref{tab:kghs} shows the results. KG-HS is competitive in sparse clutter, but struggles with dense clutter and is unable to find plans for gap scenes, due to the inflation of the object path.

\subsubsection{Real-World Experiments}
We perform a preliminary evaluation of the planner's real-world performance on a simplified problem without obstacles, see \cref{fig:physical-robots} for an example rollout. A box of size $22.5 \times 27.5\,\mathrm{cm}$ and two Pololu 3pi+ robots are placed with random orientations in close proximity to another at distances of approximately $1$\,m and $1.5$\,m from the goal, respectively. A run counts as success if the box was pushed within the same $2$\,cm and $5^\circ$ of the goal pose. Within $300$\,s, 7 out of 11 runs were successful, with an average makespan of $108.8$\,s (std:  $58.8$\,s). 
One reason for the long makespans are inefficient reconfigurations, where the robots repeatedly fail to reach their target positions. We believe that improving the controllers can lead to lower makespans.

\begin{table}[t]
\centering
\caption{\small Comparison with KG-HS~\cite{tang2024collaborative}. Scene results are averaged across two boxes, $N\in\{2,3,4\}$ robots and $100$ random draws per scene type with $95$\% CI. We report the planning success, planner time on success, makespan (kinematic rollout), and the number of arcs and reconfigurations in a plan. Results are reported if at least $20$ out of the $600$ plans are valid. Bold denotes best, measured with Welch t-test and $p<0.01$.}
\label{tab:kghs}
\setlength{\tabcolsep}{3pt}
\begin{adjustbox}{max width=\columnwidth}
\begin{tabular}{@{}ll
  S[table-format=3.1] @{\,} >{\tiny$\pm$\,}l
  S[table-format=2.1] @{\,} >{\tiny$\pm$\,}l
  S[table-format=2.1] @{\,} >{\tiny$\pm$\,}l
  S[table-format=2.1] @{\,} >{\tiny$\pm$\,}l
  S[table-format=1.1] @{\,} >{\tiny$\pm$\,}l
@{}}
\toprule
Scene & Planner & \multicolumn{2}{c}{Plan [\%]} & \multicolumn{2}{c}{$t_\mathrm{pl}$ [s]} & \multicolumn{2}{c}{$T$ [s]} & \multicolumn{2}{c}{$n_\mathrm{arc}$} & \multicolumn{2}{c}{$n_\mathrm{reconf}$} \\
\midrule
Sparse & Ours & 100.0 & 0.0 & {\bfseries 1.3} & 0.0 & {\bfseries 17.9} & 0.2 & 4.0 & 0.1 & 1.2 & 0.1 \\
 & KG-HS & 100.0 & 0.0 & 1.8 & 0.1 & 21.5 & 0.3 & 1.7 & 0.0 & 0.5 & 0.0 \\
\midrule
Dense & Ours & {\bfseries 99.8} & 0.3 & {\bfseries 2.6} & 0.1 & {\bfseries 21.0} & 0.4 & 4.1 & 0.1 & 1.8 & 0.1 \\
 & KG-HS & 9.5 & 2.3 & 25.9 & 5.6 & 34.2 & 2.7 & 5.7 & 1.3 & 2.3 & 0.5 \\
\midrule
Gap & Ours & {\bfseries 99.2} & 0.8 & 4.3 & 0.4 & 18.0 & 0.2 & 3.7 & 0.1 & 1.2 & 0.1 \\
 & KG-HS & 0.8 & 0.8 & \multicolumn{2}{c}{---} & \multicolumn{2}{c}{---} & \multicolumn{2}{c}{---} & \multicolumn{2}{c}{---} \\
\midrule
Multi-Gap & Ours & {\bfseries 73.0} & 3.6 & 8.1 & 0.4 & 22.6 & 0.8 & 4.9 & 0.1 & 1.9 & 0.1 \\
 & KG-HS & 0.0 & 0.0 & \multicolumn{2}{c}{---} & \multicolumn{2}{c}{---} & \multicolumn{2}{c}{---} & \multicolumn{2}{c}{---} \\
\bottomrule
\end{tabular}
\end{adjustbox}
\end{table}

\section{Discussion}
\label{sec:discussion}

To the best of our knowledge, we present the first planner for a team of differential drive robots to push a box in a cluttered scene.
Our initial experiments show high success rates, high quality plans, and computational efficiency, even compared to a baseline that is only able to reason about holonomic robot teams.
In addition, we demonstrate that our modeling is valid for real-world execution.
We plan to improve the control strategy, for example by employing MPC~\cite{ebel2024cooperative,tang2024collaborative}, to achieve better execution in simulation and the real world, and provide more in-depth real world experiments.
Future work could consider the extension to arbitrary polygons. Adapting to non-convex polygons might prove challenging, as the assumption of one point of contact per robot no longer holds~\cite{ebel2022finding}.

\section*{Acknowledgments}
The authors are grateful to Maria Ter-Minasyan for the help with the real world experiments, and Eckhart Cobo-Briesewitz and Mirco Richter for the discussions during this project.

\newpage
\bibliographystyle{plainnat}
\bibliography{references}

\end{document}